\documentclass[10pt,twocolumn,letterpaper]{article}
\usepackage[pagenumbers]{cvpr}
\usepackage[T1]{fontenc}
\usepackage{cuted} %

\usepackage{currfile} %

\usepackage{caption} %

\usepackage{microtype}
\usepackage{amsmath,amssymb,amsthm}
\usepackage{booktabs}
\usepackage{multirow}
\usepackage{graphicx}
\usepackage{xcolor}
\usepackage{algorithm}
\usepackage{algorithmic}
\definecolor{cvprblue}{rgb}{0.21,0.49,0.74}
\usepackage[pagebackref,breaklinks,colorlinks,allcolors=cvprblue]{hyperref}
\usepackage[capitalize]{cleveref}
\crefname{section}{Sec.}{Secs.}
\crefname{table}{Tab.}{Tabs.}
\crefname{figure}{Fig.}{Figs.}
\crefname{equation}{Eq.}{Eqs.}
\crefname{algorithm}{Alg.}{Algs.}

\newcommand{\f}{\mathbf{f}}

\usepackage{xspace}

\title{Closed-Loop Velocity Matching for Physics-Guided\\
Shape Optimization in Generative Latent Spaces}
\author{Maohua Yan\qquad\quad Runze Mao\qquad\quad
  Zhi X. Chen\thanks{Corresponding author, e-mail: \href{mailto:chenzhi@pku.edu.cn}{\nolinkurl{chenzhi@pku.edu.cn}}.}\\[4pt]
  {\normalsize School of Mechanics and Engineering Science}\\[-1pt]
  {\normalsize Peking University, Beijing, China}}
\hypersetup{pdftitle={Closed-Loop Velocity Matching for Physics-Guided Shape Optimization in Generative Latent Spaces},pdfauthor={Maohua Yan, Runze Mao, Zhi X. Chen}}

\begin{document}
\maketitle
\preCutedStrip{\vskip-16pt\relax}
\begingroup
\setlength{\stripsep}{5pt}
\renewenvironment{figure*}[1][]{\begin{strip}\captionsetup{type=figure,hypcap=false,labelfont=bf}}{\end{strip}}%
\begin{figure*}[t]
  \centering
  \includegraphics[width=\textwidth]{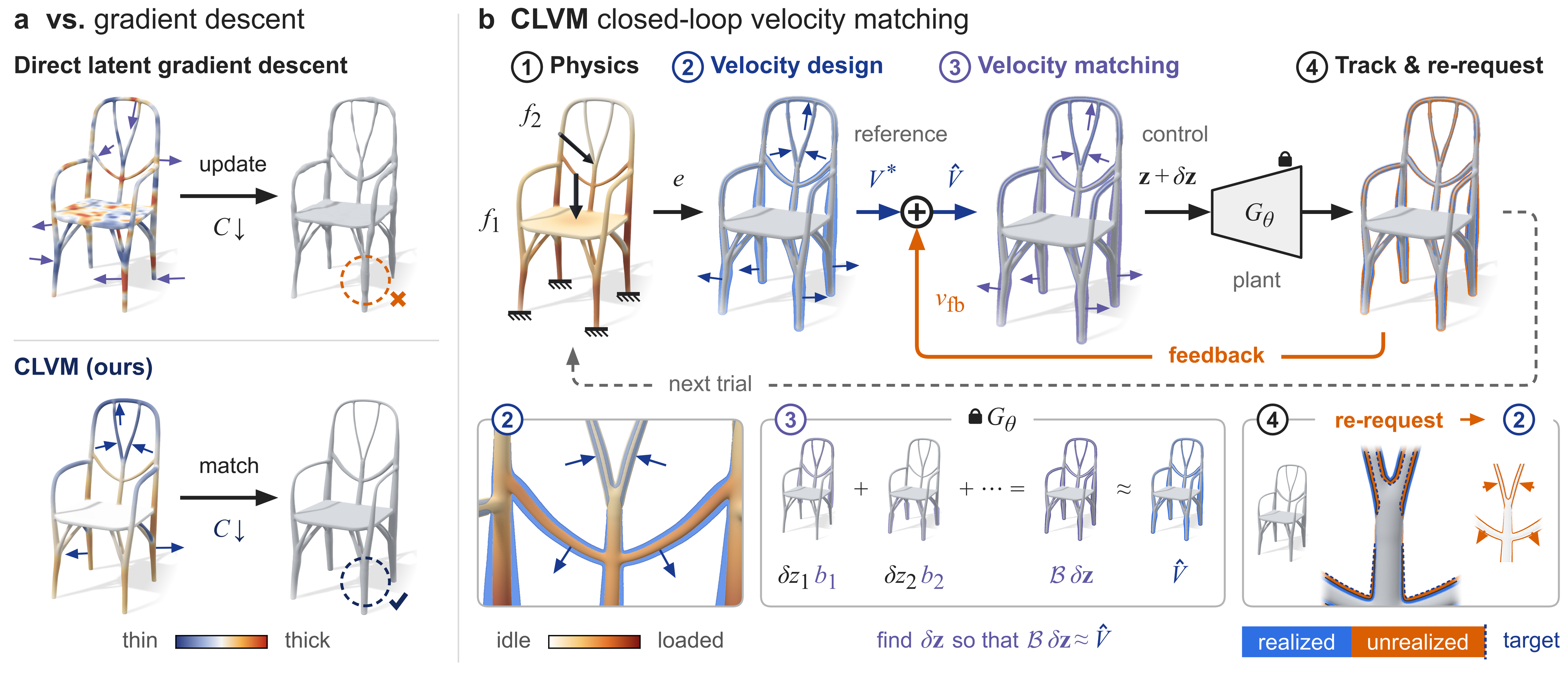}
  \caption{\textbf{(a)}~Direct latent descent distorts regions that should remain unchanged (orange circle); CLVM changes the surface where requested. \textbf{(b)}~The CLVM loop: physical sensitivity~(1), motion design~(2), velocity matching~(3), and feedback of what was not realized~(4).}
  \label{fig:core}
\end{figure*}

\endgroup
\begin{abstract}
Optimizing 3D shapes in the latent space of a pretrained generator can improve their physical performance, such as stiffness or drag. However, direct gradient descent on the physical objective concentrates changes in regions where the decoder responds strongly, often deforming the shape in unintended ways. Recent flow-based corrections keep the shape plausible, but each correction can undo part of the physical gain, and repeated corrections can turn the shape into a different design. Both problems arise because what the surface should do is left implicit. Classical level-set optimization makes it explicit as a normal velocity designed on the boundary. Adopting this perspective, we formulate physical shape optimization through a frozen 3D decoder as surface-motion control and introduce Closed-Loop Velocity Matching (CLVM). Each iteration has three stages. First, motion design specifies a target boundary velocity directly on the surface from physical sensitivities and constraints. Second, velocity matching finds the latent update that best reproduces this motion under a Sobolev metric. Finally, cumulative displacement feedback measures the gap between realized and intended surface changes and corrects subsequent requests. CLVM thus steers the motion of the surface. At matched physical gain, it preserves the input shape better than the tested baselines on both structural stiffness (Hunyuan3D-2.1) and aerodynamic drag (3DShape2VecSet). It also yields smoother geometry with less erosion of load and support surfaces.
\end{abstract}

\section{Introduction}
\label{sec:intro}

Pretrained 3D generative models decode learned latent representations into detailed objects, providing starting points for functional shape design~\cite{zhang20233dshape2vecset,zhang2024clay,trellis,hunyuan3d21,triposg}. However, a visually convincing object does not necessarily satisfy the physical demands of its intended use~\cite{mezghanni2021physically,chen2024atlas3d,guo2024physically,dso}. A generated chair may need stronger supports, and a generated car body lower aerodynamic drag. These modifications should meet three requirements of the existing design: material use should remain controlled, functional interfaces should stay in place, and characteristic geometry should be retained~\cite{stava2012stress,umetani2012guided,prevost2013make,lu2014build}. Physical optimization therefore has to settle both how much the objective improves and \emph{where and how} the improvement is realized on the surface.

Existing approaches typically optimize the latent code by backpropagating a physical objective through the decoder~\cite{remelli2020meshsdf,guillard2022deepmesh}. Differentiable simulation makes this practical, as demonstrated by PhysiOpt~\cite{physiopt}, but \emph{where} the surface changes then depends on the decoder's geometric biases as well as on the physical objective. Regions the decoder responds to strongly tend to be modified excessively, while physically critical regions it responds to weakly change little. The optimizer has no way to request ``reinforce this leg without touching the seat'' (Fig.~\ref{fig:core}a). FCSO~\cite{fcso} adds flow-based corrections that pull drifting iterates back to plausible shapes, but they anchor the shape to the generator's prior rather than to the input. Each correction can undo part of the physical gain, and after repeated cycles the result can drift into a different, equally plausible object. Both failure modes, uncontrolled surface change and identity drift, arise because \emph{what the surface should do} is left implicit.

Classical level-set optimization~\cite{osher1988fronts,allaire2004structural} makes it explicit by designing a normal velocity on the boundary and moving the boundary accordingly. A frozen decoder offers no such handle, since its surface moves through the latent code. We therefore formulate physical shape optimization through a frozen 3D decoder as a surface-motion control problem and introduce \textbf{Closed-Loop Velocity Matching (CLVM)} to solve it (Fig.~\ref{fig:core}b). The key idea is to decouple \emph{what the surface should do} from \emph{how the decoder realizes it}. Each iteration has three stages. \emph{Motion design} translates physical sensitivities and constraints into a per-vertex target velocity, formulated on the surface and anchored to the input shape. Because a decoder does not take a velocity as input, \emph{velocity matching} then finds the latent increment whose decoded surface change best approximates this target under a Sobolev metric. This approximation is inexact, so \emph{cumulative displacement feedback} compares the realized surface change against a running design reference and corrects subsequent requests. The generator weights remain frozen.

We evaluate CLVM on furniture stiffness optimization with Hunyuan3D-2.1~\cite{hunyuan3d21} and car drag optimization with 3DShape2VecSet~\cite{zhang20233dshape2vecset}. Under equal material and at matched gain, CLVM stays closer to the input than the baselines on both tasks. On furniture, it is also smoother, with less fixed-region erosion. Our contributions are:

\begin{itemize}
  \item From a level-set perspective, we formulate latent-space physical shape optimization as surface-motion control, in which the frozen decoder is a controlled system driven by a target boundary motion designed from physical requirements instead of a latent gradient.
  \item We propose Closed-Loop Velocity Matching (CLVM) to solve it. Motion design specifies what the surface should do, Sobolev-regularized matching converts it into a latent update, and displacement feedback closes the loop so that execution errors are corrected instead of accumulating.
  \item Stiffness and drag experiments on two generators show that the same three-stage pipeline transfers across representations and physical fields. Ablations further quantify each stage's contribution.
\end{itemize}

\section{Related Work}
\label{sec:related}
\noindent\textbf{Physical shape optimization through generative models.} When the geometry is produced by a pretrained generator, physical shape optimization shifts to the latent space~\cite{remelli2020meshsdf,guillard2022deepmesh}. Physics can also enter generation itself, through simulation-aware training~\cite{mezghanni2021physically,mezghanni2022physical,dso}, physics-guided sampling~\cite{physgen,threedid,pun2025brickgpt}, or per-asset optimization under physical constraints~\cite{chen2024atlas3d,guo2024physically,barber2025tides}. Closest to our setting, PhysiOpt~\cite{physiopt} backpropagates compliance and drag objectives through frozen decoders, and FCSO~\cite{fcso} adds flow-based corrections to keep the optimized code within the learned distribution (see also~\cite{sgo,gano}). Both project the physical gradient onto latent coordinates, leaving the resulting geometric change as an implicit consequence of the decoder's response. CLVM reverses this order. Physical requirements are first translated into geometric requests on the surface and then converted into a latent update, so the decoder is asked for geometry, which it was trained to produce.

\noindent\textbf{Level-set shape optimization.} The level-set method~\cite{osher1988fronts} evolves structural boundaries by solving a Hamilton--Jacobi equation driven by a physically derived normal velocity, providing a principled language for expressing where and how fast each surface point should move~\cite{allaire2004structural,vandijk2013level,allaire2021shape,wang2003level}. CLVM describes shape evolution in the same language of target normal velocities, boundary tracking, and cumulative displacement. The difference is that classical methods apply the designed velocity field directly to an explicit level-set function, while in CLVM the boundary is defined by a frozen neural decoder and the velocity field is first converted into a latent increment through the decoder's Jacobian~\cite{atzmon2019controlling,remelli2020meshsdf,mehta2022level,berzins2023neural}. This indirection keeps every iterate a shape the decoder can produce, whereas a freely moved boundary may leave the generator's shape space. In return, matching is approximate, and its errors are spatially nonuniform and accumulate over iterations, which the Sobolev metric and the cumulative displacement feedback are designed to counter.

\noindent\textbf{Controllable editing in latent spaces.} Latent-space editing ranges from semantic subspace traversal in GANs~\cite{harkonen2020ganspace,shen2020interfacegan} and point-based dragging~\cite{pan2023draggan} to part-level manipulation of implicit shapes~\cite{hao2020dualsdf,hertz2022spaghetti} and localized mask-based editing in 3D diffusion models~\cite{sella2025blendedpc,parelli20263dlatte}. In these methods the editing target comes from semantic attributes or user interaction. In ours it comes from a simulator, whose sensitivity field prescribes the desired motion at each surface point.

\providecommand{\f}{\mathbf{f}}

\section{Problem Setup}
\label{sec:setup}

\subsection{Latent-space physical optimization}
\label{sec:setup-latent}

Let $G_\theta: \mathbb{R}^d \times \mathbb{R}^3 \to \mathbb{R}$ denote a frozen pretrained 3D decoder~\cite{zhang20233dshape2vecset,hunyuan3d21} with fixed weights $\theta$. It maps a latent code $\mathbf{z} \in \mathbb{R}^d$ and a spatial query point $\mathbf{x} \in \mathbb{R}^3$ to a scalar field value, with the convention that the field is positive inside the solid. The zero level set of this field defines a surface $\partial\Omega(\mathbf{z})$ enclosing a solid region $\Omega(\mathbf{z})$. Given a physical objective $\mathcal{J}(\Omega)$ evaluated by simulation on the decoded shape and a volume equality constraint $\mathrm{Vol}(\Omega) = V_0$ (the volume of the input shape), the optimization problem is
\begin{equation}
\min_{\mathbf{z}} \; \mathcal{J}\bigl(\Omega(\mathbf{z})\bigr) \quad \text{s.t.} \quad \mathrm{Vol}\bigl(\Omega(\mathbf{z})\bigr) = V_0.
\label{eq:setup-optimization}
\end{equation}

In addition, a region $\Gamma_{\mathrm{fix}}$ of the surface $\Gamma = \partial\Omega$ (e.g., loads and supports) should stay in place, and the result should remain close to the input shape $\partial\Omega(\mathbf{z}_0)$. The objective and these three requirements (volume, fixed region, closeness to the input) are defined on the decoded surface, whereas the control variable is the latent code $\mathbf{z}$. We therefore first examine how a change in $\mathbf{z}$ moves the boundary.

\subsection{From latent increments to surface motion}
\label{sec:setup-motion}

As $\mathbf{z}$ changes, the surface $\partial\Omega(\mathbf{z})$ moves. In the level-set description~\cite{osher1988fronts}, this motion is a normal velocity field $v_n$, the signed speed at which each surface point moves along its outward normal. We take one iteration as the unit of time, so $v_n$ is also the normal displacement of that iteration. A latent increment $\delta\mathbf{z}$ perturbs the decoder field at a surface point $\mathbf{x}$ by $\nabla_{\mathbf{z}} G_\theta(\mathbf{x}, \mathbf{z})^\top \delta\mathbf{z}$ to first order. For the point to remain on the zero level set, it must move along the normal with velocity~\cite{atzmon2019controlling,remelli2020meshsdf,berzins2023neural}
\begin{equation}
  v_n(\mathbf{x}) = \mathbf{b}(\mathbf{x})^\top \delta\mathbf{z}, \quad
  \mathbf{b}(\mathbf{x}) = \frac{\nabla_{\mathbf{z}} G_\theta(\mathbf{x}, \mathbf{z})}{\|\nabla_{\mathbf{x}} G_\theta(\mathbf{x}, \mathbf{z})\|},
\label{eq:setup-boundary-velocity}
\end{equation}
where the gradients are taken with respect to the latent code and the query point. Stacking $\mathbf{b}(\mathbf{x})^\top$ over the $N$ vertices of the mesh extracted from the current surface gives the boundary response operator $\mathcal{B} \in \mathbb{R}^{N \times d}$. A latent increment moves the surface by $\mathcal{B}\,\delta\mathbf{z}$, and the column span of $\mathcal{B}$ is the set of velocity fields the decoder can produce in one step.

\begin{figure}[t]
  \centering
  \includegraphics[width=\linewidth]{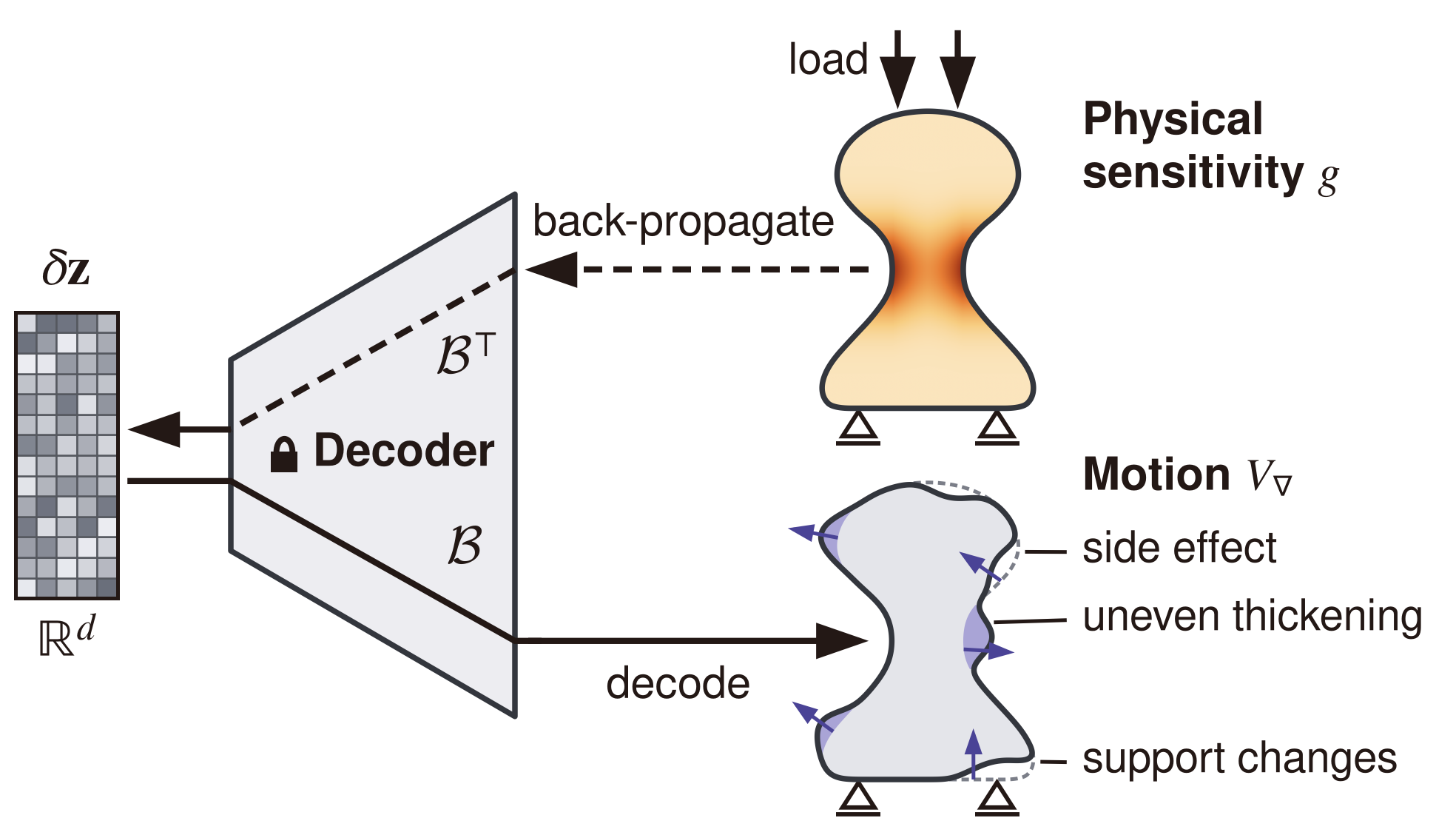}
  \caption{Direct latent descent couples back-propagation and decoding, so the surface motion $V_\nabla$ is an unplanned byproduct.}
  \label{fig:latent-to-motion}
\end{figure}

This operator makes explicit the coupling that direct latent descent leaves implicit. Let $g \in \mathbb{R}^N$ denote the shape sensitivity of $\mathcal{J}$ with respect to normal displacement~\cite{sokolowski1992introduction,delfour2011shapes}. A gradient step $\delta\mathbf{z} = -\eta\,\mathcal{B}^\top\!\mathbf{A}\,g$ induces the surface motion
\begin{equation}
V_\nabla = -\eta\,\mathcal{B}\mathcal{B}^\top\!\mathbf{A}\,g,
\label{eq:gd-surface}
\end{equation}
where $\mathbf{A}$ is the lumped area matrix and $\eta$ the step size. The surface motion is filtered through the Gram matrix $\mathcal{B}\mathcal{B}^\top$, which amplifies directions the decoder responds to strongly and suppresses the rest. A vertex where the physics calls for reinforcement but the decoder responds weakly stays nearly unchanged, while a vertex the decoder is sensitive to moves excessively (Fig.~\ref{fig:latent-to-motion}). A flow-based correction~\cite{fcso} adds a further latent increment chosen for plausibility under the prior, and its surface motion is likewise a byproduct.

\subsection{Surface-motion control formulation}
\label{sec:setup-control}

Equation~\eqref{eq:gd-surface} suggests choosing the motion before the decoder is involved. Classical level-set optimization~\cite{allaire2004structural,wang2003level} applies such a designed velocity directly to the boundary, whereas a frozen decoder induces it indirectly, as $\mathcal{B}\,\delta\mathbf{z}$. CLVM therefore first designs the target motion on the surface (\cref{sec:design}) and then solves for the latent update that best reproduces it (\cref{sec:match}).

At iteration $k$, let $\hat{V}_k \in \mathbb{R}^N$ denote the target normal velocity designed from physical sensitivities, the volume constraint, and geometric safeguards. The matching step seeks the latent increment that minimizes the discrepancy between the linearized boundary response and this target~\cite{berzins2023neural}:
\begin{equation}
\delta\mathbf{z}_k = \operatorname*{arg\,min}_{\delta\mathbf{z}} \bigl\| \mathcal{B}_k\,\delta\mathbf{z} - \hat{V}_k \bigr\|_{\mathbf{M}}^2 + \mu_k \|\delta\mathbf{z}\|^2,
\label{eq:setup-control}
\end{equation}
where $\mathcal{B}_k$ is the boundary response operator at the current shape, $\|\cdot\|_{\mathbf{M}}$ is a metric on the surface that controls the spatial character of the approximation error (\cref{sec:match}), and $\mu_k > 0$ is a Levenberg--Marquardt damping parameter~\cite{levenberg1944method,marquardt1963algorithm}. The latent code is then updated as $\mathbf{z}_{k+1} = \mathbf{z}_k + \delta\mathbf{z}_k$ and decoded. To first order, the surface moves by
\begin{equation}
V_{\mathrm{CLVM}} = \mathcal{B}_k(\mathcal{B}_k^\top\!\mathbf{M}\mathcal{B}_k+\mu_k\mathbf{I})^{-1}\mathcal{B}_k^\top\!\mathbf{M}\,\hat{V}_k.
\label{eq:clvm-surface}
\end{equation}
In contrast to Eq.~\eqref{eq:gd-surface}, the decoder's bias is confined to the realization of the request, where the part inside the column span of $\mathcal{B}_k$ is reproduced up to the damping $\mu_k$ instead of being reweighted by $\mathcal{B}\mathcal{B}^\top$.

\begin{figure}[t]
  \centering
  \includegraphics[width=\linewidth]{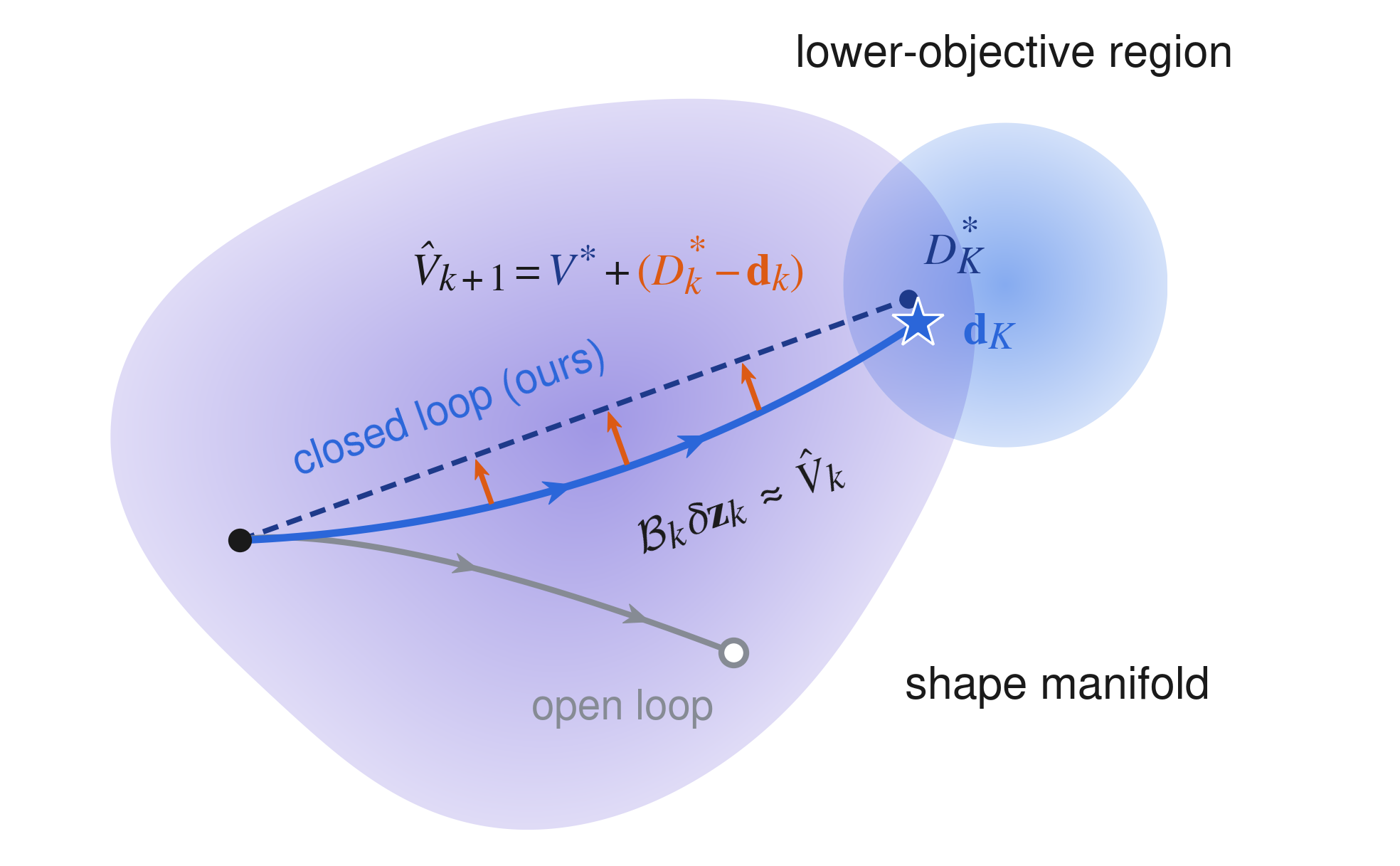}
  \caption{With feedback (orange), the realized displacement $\mathbf{d}_k$ tracks the cumulative reference $D^*_k$ (dashed) and ends near it after $K$ iterations; without feedback (open loop), matching errors accumulate and the path drifts. The formula abbreviates Eq.~\eqref{eq:target-free}.}
  \label{fig:loop}
\end{figure}

Matching is inexact for two reasons. The target generally lies outside the column span of $\mathcal{B}_k$, and the decoder is nonlinear, so a finite latent step deviates from the linearized prediction $\mathcal{B}_k \delta\mathbf{z}_k$. Left alone, these errors accumulate over iterations. CLVM therefore closes the loop (Fig.~\ref{fig:loop}). Let $D^*_k$ denote the accumulated target displacement up to iteration $k$, the sum of the design requests recorded so far, and $\mathbf{d}_k$ the normal displacement of the decoded surface measured from the input shape $\partial\Omega(\mathbf{z}_0)$ (both evaluated as described in Sec.~\ref{sec:track}). The tracking error $\boldsymbol{\Delta}_k = \mathbf{d}_k - D^*_k$ is fed back into the design of $\hat{V}_{k+1}$, so that changes left unrealized in earlier iterations shape later requests.

This defines a closed-loop control system~\cite{astrom2021feedback} with reference $D^*_k$, measured output $\mathbf{d}_k$, error $\boldsymbol{\Delta}_k$, and control input $\delta\mathbf{z}_k$, which realizes the request $\hat{V}_k$. Three questions remain: what motion to request ($\hat{V}_k$), how to realize it through the decoder ($\mathbf{M}$), and how to correct what was not realized ($\boldsymbol{\Delta}_k$).

\section{Closed-Loop Velocity Matching}
\label{sec:method}

CLVM implements the control loop of Sec.~\ref{sec:setup-control} (Fig.~\ref{fig:core}b, Algorithm~\ref{alg:clvm}). Sections~\ref{sec:design}--\ref{sec:track} answer the three questions in order.

\begin{algorithm}[t]
\caption{CLVM: one accepted iteration}
\label{alg:clvm}
\small
\renewcommand{\algorithmicrequire}{\textbf{Input:}}
\renewcommand{\algorithmicensure}{\textbf{Output:}}
\begin{algorithmic}[1]
\REQUIRE $\mathbf{z}_k,\;D^*_{k-1},\;\mathbf{d}_{k-1}$
\STATE $g_k \gets \operatorname{Sensitivity}(\Omega(\mathbf{z}_k))$
\STATE $V^*,\,V_c \gets \operatorname{DesignMotion}(g_k,\,\mathbf{d}_{k-1},\,D^*_{k-1})$ \hfill $\triangleright$ Eq.~\eqref{eq:design}
\STATE $\hat{V}_k \gets \Pi(tV^*+V_c-\Delta^\tau)$ \hfill $\triangleright$ Eq.~\eqref{eq:target-free}
\STATE $\delta\mathbf{z}_k \gets \operatorname{MatchVelocity}(\hat{V}_k,\,\mathcal{B}_k)$ \hfill $\triangleright$ Eq.~\eqref{eq:setup-control}
\STATE $\mathbf{z}_{k+1} \gets \mathbf{z}_k+\delta\mathbf{z}_k$
\STATE $\mathbf{d}_k \gets \operatorname{Measure}(\Omega(\mathbf{z}_{k+1}),\,\Omega(\mathbf{z}_0))$
\STATE \textbf{if} $\rho_k$ is above the threshold: $D^*_k \gets D^*_{k-1}+q_k$
\ENSURE $\mathbf{z}_{k+1},\;D^*_k,\;\mathbf{d}_k$
\end{algorithmic}
\end{algorithm}

\subsection{Motion design}
\label{sec:design}

Motion design takes place on the surface, before the latent code is involved. The starting point is the shape sensitivity $g_k \in \mathbb{R}^N$, the derivative of $\mathcal{J}$ with respect to outward normal displacement at each surface vertex~\cite{sokolowski1992introduction,delfour2011shapes}. For compliance, $g_k$ is the negative strain energy density~\cite{allaire2004structural}, and for the drag coefficient $C_d$ (Sec.~\ref{sec:exp-cars}), $g_k = \partial C_d / \partial \mathbf{n}$. We normalize it by its RMS value to a dimensionless driving signal $s$. Using $-s$ directly as the target velocity would ignore the volume constraint and leave the regularity of the requested change uncontrolled. We instead solve a design problem for a volume-preserving redistribution that balances physical descent against geometric regularity:
\begin{equation}
\begin{aligned}
&\min_V\;\langle s,V\rangle_a+\tfrac12\|V\|_{\mathrm{step}}^2
               +\tfrac12\|\mathbf d+V\|_{\mathrm{dest}}^2\\
&\text{s.t.}\quad\langle \mathbf{1},V\rangle_a=0,
\end{aligned}
\label{eq:design}
\end{equation}
where $\langle u, v \rangle_a = u^\top\!\mathbf{A}\,v$ is the area-weighted inner product, $\mathbf{d}$ is the cumulative displacement measured after the previous step (we omit the iteration index within one iteration), and the constraint imposes zero net volume change. The linear term drives material toward regions where the objective benefits most. The two metrics are $H^1$-type norms, an area term plus a surface-gradient term (weights in the supplement), as in Hilbertian velocity regularization for level-set optimization~\cite{burger2003framework,degournay2006velocity}. The step metric regularizes each individual velocity and treats fixed vertices as zero boundary values, so the velocity decays smoothly to zero at fixed interfaces without an explicit mask. The destination metric regularizes the accumulated change $\mathbf{d} + V$, keeping the total deviation from the input small and smooth. Because the input $\partial\Omega(\mathbf{z}_0)$ lies on the learned shape manifold, staying close to it also keeps the result near a plausible shape, without a correction toward the prior~\cite{fcso}. The request thus carries the three requirements of Sec.~\ref{sec:intro}, with material handled by the constraint, interfaces by the step metric and Eq.~\eqref{eq:target-fixed}, and characteristic geometry by the destination metric.

Before it is sent to the matching stage, the solution $V^*$ is scaled by a factor $t$ to the trust-region radius $\tau$, the size allowed for one step, and corrected for the errors of earlier steps. A volume correction $V_c$~\cite{feppon2020null} removes the volume drift measured after the previous decode, and the feedback $\Delta^\tau$ ($v_{\mathrm{fb}}$ in Fig.~\ref{fig:core}) is computed from the tracking error $\boldsymbol{\Delta}$ of Sec.~\ref{sec:setup-control}. The resulting target velocity is
\begin{subequations}
\label{eq:track}
\begin{align}
\hat{V}_i &= \Pi_i\!\bigl(tV^*_i+V_{c,i}-\Delta_i^\tau\bigr)
\quad \text{(free vertices),} \label{eq:target-free}\\
\hat{V}_i &= \Pi_i\!\bigl(-\mathrm{clip}_\tau(d_i)\bigr)
\quad \text{(fixed vertices),} \label{eq:target-fixed}
\end{align}
\end{subequations}
where $\Pi$ clips each request so that members do not merge and walls do not puncture. At fixed vertices the target reverses the displacement the decoder has introduced, instead of requesting zero motion.

\subsection{Velocity matching}
\label{sec:match}

Matching solves Eq.~\eqref{eq:setup-control} for the latent increment $\delta\mathbf{z}_k$ that best reproduces $\hat{V}_k$ through the decoder. It leaves a residual (\cref{sec:setup-control}) whose distribution is set by the metric $\mathbf{M}$.

Under an area-weighted norm, the solver is free to concentrate the error in a small region if doing so reduces the global cost. On a chair, this can mean fitting the seat closely while leaving a leg largely unmatched. We counter this by measuring the residual in a Sobolev-type metric
\begin{equation}
\mathbf{M} = \frac{1}{|\Gamma|}\bigl(\mathbf{A} + l^2\mathbf{L}_\Gamma\bigr),
\label{eq:sobolev-metric}
\end{equation}
where $\mathbf{L}_\Gamma$ is the cotangent-weight surface Laplacian~\cite{pinkall1993computing,meyer2003discrete}, $|\Gamma|$ the surface area, and $l$ a length scale. The Laplacian term penalizes sharp spatial variation in the residual, such as the jump at the border of an unmatched region, so that the residual spreads out instead of concentrating. This metric adapts the Sobolev smoothing principle from shape and geometry optimization~\cite{sundaramoorthi2007sobolev,schulz2016computational,dick2022combining,nicolet2021large} to the matching residual.

The resulting normal equation is solved by a few matrix-free conjugate-gradient steps~\cite{martens2010deep,hestenes1952methods} (supplement).

\subsection{Closing the loop: displacement tracking and corrective feedback}
\label{sec:track}

Since matching is inexact (Sec.~\ref{sec:setup-control}), CLVM tests each decoded step, tracks the realized normal displacement $\mathbf{d}_k$ from the input surface against the cumulative reference $D^*_k$, and feeds their discrepancy into the next request.

\noindent\textit{Trust-region acceptance.} Because the decoder is nonlinear, each iteration is a trial inside a trust region of radius $\tau$~\cite{conn2000trust}, rejected if the decoded shape shows an unacceptable objective increase or loses structural connectivity. A rejected trial shrinks $\tau$ and is retried, while an accepted one expands it (criteria and schedule in the supplement).

\noindent\textit{Displacement feedback and anti-windup.} After an accepted step, the feedback-free request $q_k = \Pi(tV^* + V_c)$ is added to the reference, $D^*_k = D^*_{k-1} + q_k$, provided the realization ratio $\rho_k = \langle\mathcal{B}_k\delta\mathbf{z}_k,\,\hat{V}_k\rangle_a / \langle\hat{V}_k,\,\hat{V}_k\rangle_a$, the fraction of the request reproduced to first order, exceeds a fixed threshold. Otherwise the step is kept without advancing $D^*_k$, which prevents windup~\cite{astrom2021feedback}, an unbounded build-up of error along directions the decoder cannot reproduce. The reference is then compared with the realized displacement, giving the tracking error $\boldsymbol{\Delta}_k = \mathbf{d}_k - D^*_k$, reported as $E_{\mathrm{track}} = \|\boldsymbol{\Delta}_k\|_a / \|D^*_k\|_a$. To close the loop, its mean-removed, truncated form $\Delta^\tau$ is subtracted in Eq.~\eqref{eq:target-free}, which gives under-realized regions additional requests and pulls overshooting regions back (Fig.~\ref{fig:loop}). The mean is removed to avoid volume bias, and the truncation is a second guard against windup.

\noindent\textit{Tracking across remeshed surfaces.} This comparison needs both fields at the same surface points, but each decode extracts a new mesh. History is therefore stored on the fixed input mesh $\Gamma_0$. Each vertex of the current mesh is paired with its closest point on $\Gamma_0$. The signed distance of the pair defines $\mathbf{d}_k$ (positive outside $\Gamma_0$), and at that point $D^*_k$ is read and $q_k$ accumulated with barycentric weights (supplement).

\section{Experiments}
\label{sec:experiments}

\begin{table*}[!t]
  \centering
  \caption{Stiffness optimization at matched gain (50 chairs and 50 tables, Hunyuan3D-2.1; medians): first state reaching $\Delta C = 20\%$ or $40\%$. $\delta_{\mathrm{fix}}$: depth to which the original load and support regions are no longer covered by material, in cells $h = 2.01/128$ of the $128^3$ grid; $R$: displacement roughness, in $h$; CD: symmetric area-weighted Chamfer distance to the input shape, in $10^{-3}$ of its bounding-box diagonal; ID: DINOv2 cosine similarity to the input shape, averaged over 10 views; $n$: number of shapes (of 50) reaching the level. Bold: best.}
  \label{tab:main}
  \small
  \setlength{\tabcolsep}{8pt}
  \begin{tabular}{@{}ll ccccc ccccc@{}}
  \toprule
   & & \multicolumn{5}{c}{\textbf{(A)} $\Delta C=20\%$, $|\Delta V|\le 2\%$}
     & \multicolumn{5}{c}{\textbf{(B)} $\Delta C=40\%$, $|\Delta V|\le 2\%$} \\
  \cmidrule(lr){3-7}\cmidrule(l){8-12}
   & Method
   & $n$ & $\delta_{\mathrm{fix}}{\downarrow}$ & $R{\downarrow}$ & CD${\downarrow}$ & ID${\uparrow}$
   & $n$ & $\delta_{\mathrm{fix}}{\downarrow}$ & $R{\downarrow}$ & CD${\downarrow}$ & ID${\uparrow}$ \\
  \midrule
  \multirow{5}{*}{Chairs}
   & GD          & 46 & 0.279 & 0.281 & 6.84 & 0.745 & 36 & 0.347 & 0.358 & 11.42 & 0.620 \\
   & ICTM        & 50 & 0.146 & 0.158 & 1.92 & 0.965 & 42 & 0.193 & 0.211 & 4.86 & 0.889 \\
   & SGO         & 48 & 0.071 & 0.171 & 1.37 & 0.960 & 38 & 0.105 & 0.287 & 3.15 & 0.874 \\
   & FCSO        & 50 & 0.078 & 0.165 & 0.87 & 0.960 & 41 & 0.112 & 0.259 & 2.38 & 0.906 \\
   & CLVM (ours) & 47 & \textbf{0.027} & \textbf{0.047} & \textbf{0.52} & \textbf{0.983} & 39 & \textbf{0.048} & \textbf{0.104} & \textbf{1.63} & \textbf{0.947} \\
  \midrule
  \multirow{5}{*}{Tables}
   & GD          & 46 & 0.025 & 0.210 & 1.29 & 0.891 & 34 & 0.026 & 0.197 & 10.79 & 0.637 \\
   & ICTM        & 49 & 0.076 & 0.213 & 1.70 & 0.881 & 38 & 0.090 & 0.255 & 6.46 & 0.808 \\
   & SGO         & 47 & 0.030 & 0.183 & 1.36 & 0.920 & 36 & 0.037 & 0.346 & 3.40 & 0.804 \\
   & FCSO        & 48 & 0.026 & 0.222 & 1.47 & 0.951 & 39 & 0.029 & 0.332 & 3.83 & 0.911 \\
   & CLVM (ours) & 47 & \textbf{0.002} & \textbf{0.067} & \textbf{0.53} & \textbf{0.994} & 37 & \textbf{0.019} & \textbf{0.152} & \textbf{3.23} & \textbf{0.918} \\
  \bottomrule
  \end{tabular}
\end{table*}

We test whether, at matched gain, designing the motion on the surface meets the three requirements of Sec.~\ref{sec:intro} better than latent-space baselines (Sec.~\ref{sec:exp-main}), what each stage contributes (Sec.~\ref{sec:exp-ablation}), and whether the formulation transfers to another generator and objective (Sec.~\ref{sec:exp-cars}).

\subsection{Experimental setup}
\label{sec:exp-setup}

\noindent\textbf{Tasks.} We optimize the stiffness of furniture from Hunyuan3D-2.1~\cite{hunyuan3d21}. Following FCSO~\cite{fcso}, we generate 50 chairs and 50 tables from ABO~\cite{collins2022abo} images. A load acts on the functional surface, and leg ends are clamped. These fixed regions are shared by all methods. The objective is compliance $C$ under equal volume~\cite{bendsoe2003topology} (Eq.~\eqref{eq:setup-optimization}). Car drag reduction is in Sec.~\ref{sec:exp-cars}.

\noindent\textbf{Baselines and protocol.} We compare against GD (direct latent descent, PhysiOpt~\cite{physiopt}), ICTM~\cite{ictm}, SGO~\cite{sgo}, and FCSO~\cite{fcso}. All four follow the objective gradient in latent space, leaving sensitivities and decoder response coupled (Sec.~\ref{sec:setup-motion}). They receive the same two equality constraints that CLVM enforces in its motion design, namely equal volume, $\mathrm{Vol}(\Omega) = V_0$, and fixed regions (an unchanged signed distance from the load and support interfaces of the input shape to the decoded surface). Both enter through an augmented Lagrangian~\cite{hestenes1969multiplier,powell1969method}. FCSO optimizes the augmented objective directly, while GD, SGO, and ICTM add the exact gradient of the constraint terms to that of their own objective, so that each method keeps its step rule. All share the penalty weights $\mu_V = 200$ and $\mu_F = 2$, with multipliers starting from zero and ten updates per run. CLVM stops by its trust-region criterion. We compare the methods at matched gain and equal volume (first state reaching $\Delta C = 20\%$ or $40\%$ with $|\Delta V| \le 2\%$), evaluated by a common independent FEM solver.

\noindent\textbf{Metrics.} The gain is $\Delta C = 1 - C/C_0$ for an input compliance $C_0$. Material is equal within $\pm 2\%$. Interfaces are measured by the fixed-region erosion $\delta_{\mathrm{fix}}$, the depth to which the original load and support regions are no longer covered by material. Characteristic geometry is measured by displacement roughness $R$, the Chamfer distance CD~\cite{fan2017point} to the input shape, and an identity score ID, the DINOv2~\cite{oquab2024dinov2} cosine similarity between renders of the result and of its own input shape. Detailed definitions are in the supplement.

\subsection{Equal-material stiffness optimization}
\label{sec:exp-main}

Table~\ref{tab:main} compares the methods at matched gain and equal volume, so the differences reflect how the gain is obtained. Each cell is a median over the $n$ shapes of a category on which the method reaches the level (at least 46 of 50 at $20\%$ and 34 to 42 at $40\%$, with CLVM above GD and below FCSO and ICTM). CLVM is best in all 16 comparisons. On chairs at $\Delta C = 20\%$, its fixed-region erosion is $0.027$ against $0.071$--$0.279$ for the baselines, its roughness $0.047$ against $0.158$--$0.281$, its Chamfer distance $0.52$ against $0.87$--$6.84$, and its identity score $0.983$ against at most $0.965$. The margins are narrowest on tables at $40\%$ (CD $3.23$ against $3.40$, ID $0.918$ against $0.911$). We attribute these differences to the decoupled formulation, in which specifying where material should go avoids needless distortion elsewhere.

\begin{figure*}[!t]
  \centering
  \includegraphics[width=\textwidth]{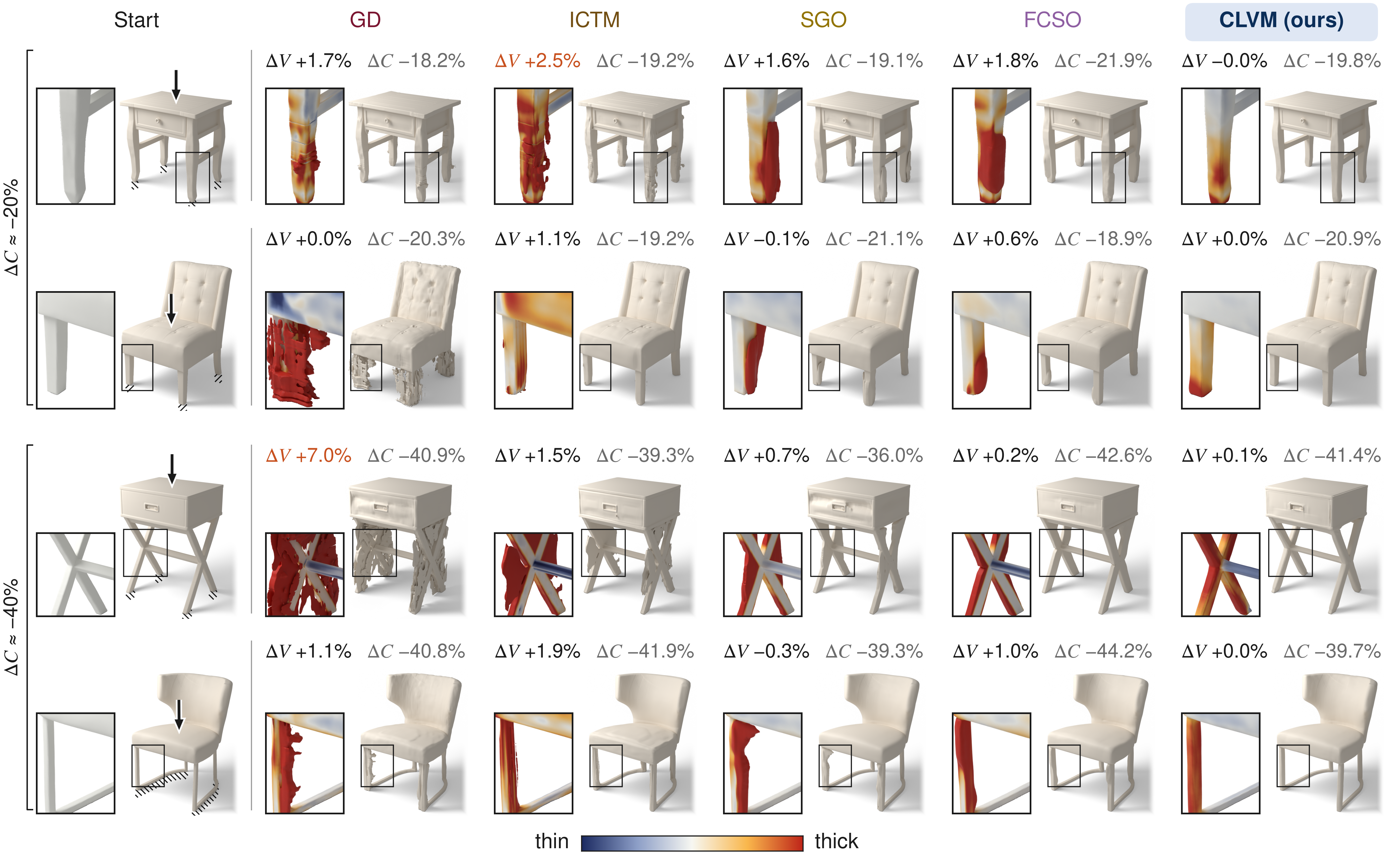}
  \caption{Optimized furniture at matched gain: $\Delta C \approx 20\%$ (top) and $\approx 40\%$ (bottom). Start column: the input shape with load (arrow) and supports (hatching). Insets enlarge the boxed region; their color marks where the surface became thinner or thicker than the input. Labels: volume change $\Delta V$ (orange: outside the $\pm 2\%$ tolerance; such states do not enter Table~\ref{tab:main}) and compliance change $-\Delta C$.}
  \label{fig:qual}
\end{figure*}

In Fig.~\ref{fig:qual}, at the same gain, the baselines leave ragged or bulging members in the boxed regions, while CLVM thickens and thins them smoothly.

\begin{figure*}[t]
  \centering
  \includegraphics[width=\textwidth]{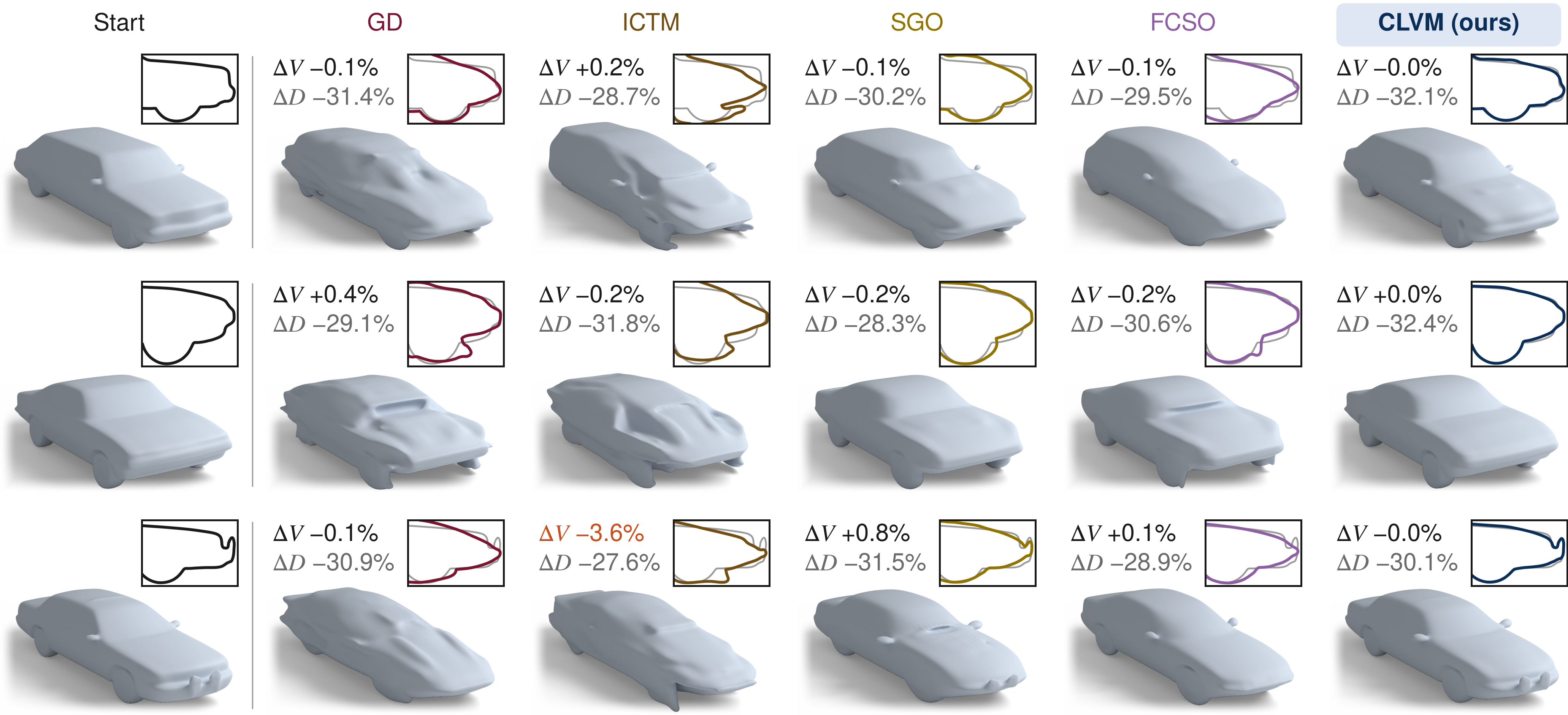}
  \caption{Optimized cars at matched predicted drag reduction ($\approx 30\%$). Insets overlay the side profile of the front end on that of the input shape (gray). Labels: volume change $\Delta V$ (orange: outside the tolerance) and change in predicted drag $\Delta D$.}
  \label{fig:cars}
\end{figure*}

\subsection{Ablation study}
\label{sec:exp-ablation}

Table~\ref{tab:ablation} switches off one stage at a time. All variants share the trust region and acceptance test.

\noindent\textbf{w/o motion design.} The target is the raw sensitivity (mean-removed, zeroed at fixed vertices, clipped). The changed region becomes rougher ($R_{\mathrm{changed}}$ from $0.273$ to $0.335$), the request is tracked less closely ($E_{\mathrm{track}}$ from $0.073$ to $0.097$), and the gain drops ($\Delta C_{\max}$ from $50.3\%$ to $44.3\%$).

\begin{table}[t]
  \centering
  \caption{Ablation on 100 shapes (50 chairs and 50 tables; means over shapes; $E_{\mathrm{step}}$: per shape, median over trials). $\Delta C_{\max}$: largest compliance reduction among states with $|\Delta V| \le 2\%$ (\%); $E_{\mathrm{step}} = \|\delta\mathbf{d}_k - \mathcal{B}_k\delta\mathbf{z}_k\|_a / \|\mathcal{B}_k\delta\mathbf{z}_k\|_a$: relative difference between the normal displacement $\delta\mathbf{d}_k$ decoded for a latent step and its first-order prediction; $E_{\mathrm{track}}$: tracking error at the last step (Sec.~\ref{sec:track}); $R_{\mathrm{changed}}$: displacement roughness restricted to the changed region, at the state of $\Delta C_{\max}$. In parentheses: the stage each measure probes. Bold: best; underlined: worst. $-$: replaced by its simplest alternative. All variants preserve topology.}
  \label{tab:ablation}
  \small
  \setlength{\tabcolsep}{1.5pt}
  \begin{tabular*}{\linewidth}{@{\extracolsep{\fill}}l cccc@{}}
  \toprule
  Variant & $\Delta C_{\max}{\uparrow}$ & $E_{\mathrm{step}}{\downarrow}$ & $E_{\mathrm{track}}{\downarrow}$ & $R_{\mathrm{changed}}{\downarrow}$ \\[-1pt]
   & & {\scriptsize (matching)} & {\scriptsize (feedback)} & {\scriptsize (design, matching)} \\
  \midrule
  CLVM (full)           & \textbf{50.3} & \textbf{0.431} & \textbf{0.073} & \textbf{0.273} \\
  $-$ motion design     & 44.3 & 0.647 & 0.097 & 0.335 \\
  $-$ velocity matching & 36.8 & 2.599 & 0.112 & 0.307 \\
  $-$ feedback          & 48.1 & 0.550 & \underline{0.648} & 0.277 \\
  GD-TR                 & \underline{24.5} & \underline{4.960} & 0.134 & \underline{0.401} \\
  \bottomrule
  \end{tabular*}
\end{table}

\noindent\textbf{w/o velocity matching.} The designed target reaches the latent space via one gradient step instead of the matching solution. This variant loses the most, with $\Delta C_{\max}$ falling to $36.8\%$ and the per-step error rising from $0.431$ to $2.599$.

\noindent\textbf{w/o feedback.} No tracking error is fed back, and fixed vertices request zero motion. The gain changes little ($48.1\%$), but the tracking error rises from $0.073$ to $0.648$, so the shape no longer ends where it was designed to. Unrealized early changes are not recovered. In the full method they are, since a single step is realized imperfectly ($E_{\mathrm{step}} = 0.431$) and the final shape still stays within $0.073$ of the design.

\noindent\textbf{GD-TR} (latent descent in this loop) tests the loop without design and matching. Design is replaced by raw sensitivity and matching by a single gradient step, while feedback and fixed-vertex correction remain active. It reaches $\Delta C_{\max} = 24.5\%$ against $50.3\%$, with the largest per-step error ($4.960$) and the roughest changes ($0.401$).

\subsection{Aerodynamic drag on a different generator}
\label{sec:exp-cars}

\begin{table}[t]
  \centering
  \caption{Drag optimization on a pool of 99 cars (3DShape2VecSet) at matched predicted drag reduction $\Delta D$. KD: kernel distance~\cite{binkowski2018demystifying} between DINOv2 features of the optimized cars and of 264 cars newly sampled from the same prior; CD and ID as in Table~\ref{tab:main} (medians over the $n$ cars that reach the level). Bold: best.}
  \label{tab:cars}
  \small
  \setlength{\tabcolsep}{3.5pt}
  \begin{tabular}{@{}l cccc cccc@{}}
  \toprule
   & \multicolumn{4}{c}{\textbf{(A)} $\Delta D=10\%$} & \multicolumn{4}{c}{\textbf{(B)} $\Delta D=30\%$} \\
  \cmidrule(lr){2-5}\cmidrule(l){6-9}
  Method & $n$ & KD${\downarrow}$ & CD${\downarrow}$ & ID${\uparrow}$ & $n$ & KD${\downarrow}$ & CD${\downarrow}$ & ID${\uparrow}$ \\
  \midrule
  GD          & 91 & 0.25 & 2.36 & 0.945 & 65 & 0.57 & 4.57 & 0.887 \\
  ICTM        & 98 & 0.08 & 0.88 & 0.978 & 85 & 0.35 & 2.85 & 0.914 \\
  SGO         & 95 & 0.15 & 2.03 & 0.952 & 81 & 0.18 & 2.93 & 0.936 \\
  FCSO        & 99 & 0.07 & 0.60 & 0.987 & 87 & 0.13 & 1.82 & 0.959 \\
  \midrule
  CLVM (ours) & 98 & \textbf{0.06} & \textbf{0.40} & \textbf{0.994} & 83 & \textbf{0.08} & \textbf{1.20} & \textbf{0.976} \\
  \bottomrule
  \end{tabular}
\end{table}

We apply the same algorithm to car drag optimization with 3DShape2VecSet~\cite{zhang20233dshape2vecset}, following~\cite{fcso}, on 99 held-out cars. Drag is predicted by a Transolver-style Transformer~\cite{wu2024transolver} trained on ShapeNet-Car CFD data~\cite{umetani2018learning}. It maps the coordinates and outward normal of each surface vertex to the surface pressure, which is integrated over the body to give the pressure drag. All car drag values in this paper are its predictions. The shape sensitivity is $g_k = \partial C_d / \partial \mathbf{n}$ (Sec.~\ref{sec:design}), and the volume constraint and three stages are identical. As in~\cite{fcso}, the comparison has no fixed regions, so the whole body surface may change and $\delta_{\mathrm{fix}}$ is not defined.

Table~\ref{tab:cars} compares the methods at matched predicted reductions of 10\% and 30\%. Each cell is evaluated on the $n$ cars that reach the level (at least 91 of 99 at $10\%$ and 65 to 87 at $30\%$, with CLVM at 98 and 83, between SGO and FCSO). CLVM is best on all three measures at both levels. Its kernel distance to fresh samples of the same prior (KD) is $0.06$ and $0.08$ against $0.07$--$0.25$ and $0.13$--$0.57$ for the baselines, its Chamfer distance $0.40$ and $1.20$ against $0.60$--$2.36$ and $1.82$--$4.57$, and its identity score $0.994$ and $0.976$ against at most $0.987$ and $0.959$. In Fig.~\ref{fig:cars}, CLVM reaches the same reduction with small adjustments that follow the drag sensitivity, whereas the baselines reshape the front end or dent the body. The surface-motion control formulation transfers across generators and objectives. The physical field and constraint specification are adapted to each task, while design, matching, and feedback remain the same.

\begin{figure}[!tb]
  \centering
  \includegraphics[width=\linewidth]{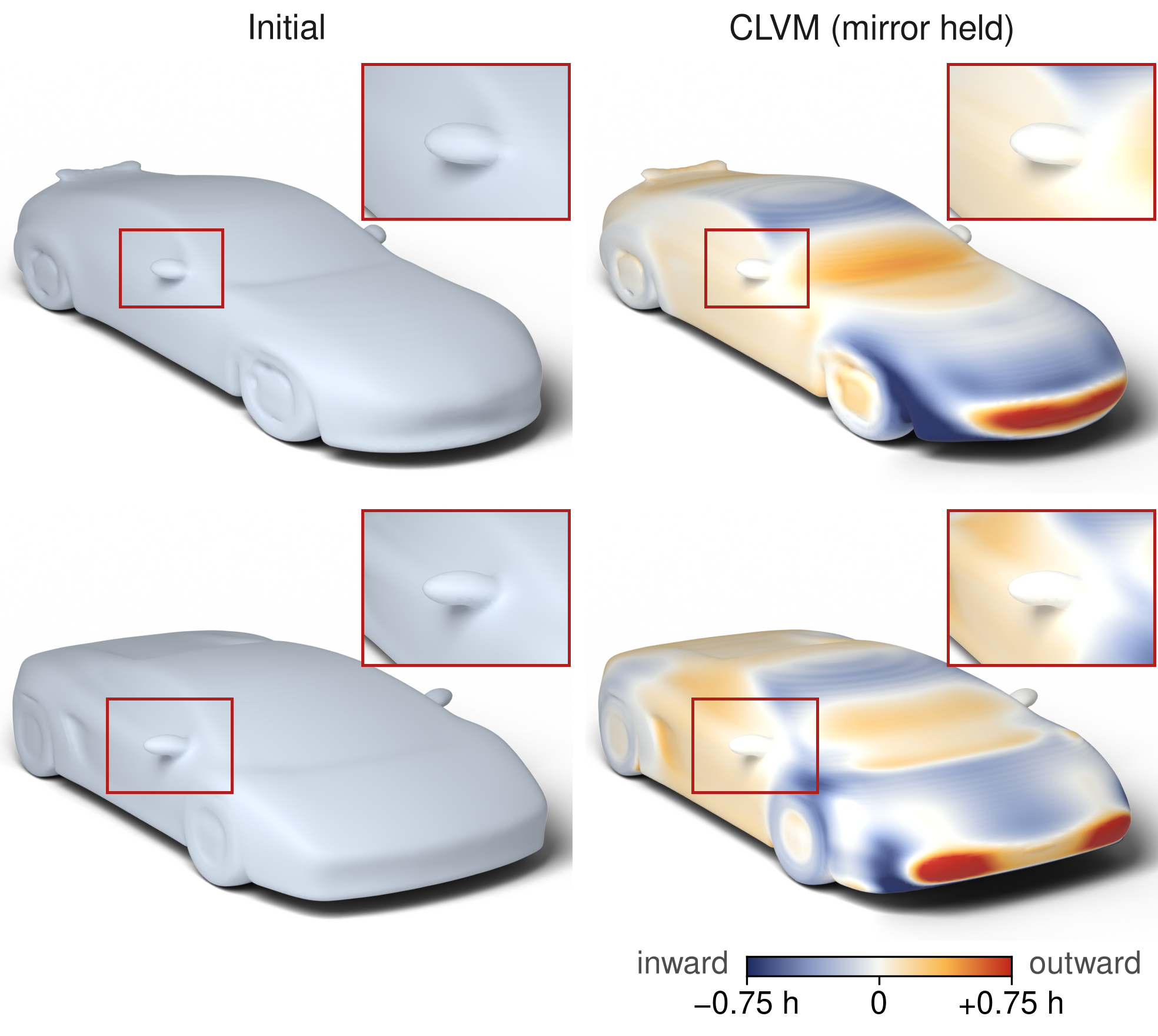}
  \caption{Drag optimization with the side mirrors fixed: two cars at a predicted drag reduction of $\approx 30\%$. Color: normal displacement from the initial shape, in cells $h$ of the car grid. Insets: the mirrors stay in place while the body around them is reshaped.}
  \label{fig:mirrors}
\end{figure}

\noindent\textbf{Keeping a chosen region fixed.} A further advantage of prescribing the motion on the surface is that a chosen region can be kept in place. It is left out of the motion design, and its vertices receive the request of Eq.~\eqref{eq:target-fixed}, which pushes back the displacement the decoder introduces. The region is a set of surface vertices chosen per shape, and no penalty term or weight is involved, unlike the penalties (Sec.~\ref{sec:exp-setup}) or null-space projections~\cite{gano} used in latent-space descent. We fix both side mirrors, located on the input car by a geometric rule (supplement), and optimize the rest of the body for drag. At a predicted drag reduction of $30\%$ (Fig.~\ref{fig:mirrors}), the body around the mirrors is reshaped while the fixed surface moves by $0.024h$ and $0.026h$ on average (with $h$ the car grid cell), seven to nine times less than without the constraint ($0.22h$ and $0.19h$, the former in a run that stops at $29.9\%$). On the four further cars whose mirrors moved most without the constraint, fixing them lowers this displacement from $0.32$--$0.36h$ to $0.08$--$0.13h$ at the same level.

\subsection{Cost}
\label{sec:exp-cost}

Each CLVM trial requires one simulation and a few CG steps (two decoder forward passes and one backward each), and no flow or score network is evaluated. A full run takes a median of $15.7$ min per shape (interquartile range $13.3$--$19.4$ over 100 shapes, on one NVIDIA A800 with 80\,GB), against $11.6$ ($8.6$--$15.8$) for GD, $13.8$ ($10.0$--$18.4$) for SGO, $28.8$ ($22.8$--$36.2$) for ICTM, and $73.9$ ($60.7$--$99.0$) for FCSO, all with the constraints of Sec.~\ref{sec:exp-setup}.

\section{Conclusion}
\label{sec:conclusion}

Optimizing a 3D shape through a frozen generator need not leave surface motion as an uncontrolled byproduct of latent gradients. CLVM reformulates this optimization as closed-loop surface-motion control, combining level-set motion design with pretrained decoders. By prescribing regularized velocities on the surface, matching them in a Sobolev metric, and correcting unrealized displacements across iterations, it steers material toward physically critical regions while maintaining volume, functional interfaces, and characteristic geometry, without retraining or auxiliary prior networks. Consistent gains in stiffness and drag on two generators support treating frozen decoders as controllable geometric systems. CLVM is currently limited to the input topology and to the decoder's expressiveness, which topological transitions and lightweight decoder adaptation could relax.

\section*{LLM Usage Statement}
\label{sec:llm-statement}

ChatGPT (OpenAI) and Claude (Anthropic) were used to assist with literature discovery, \LaTeX{} formatting, and polishing author-written drafts. All cited references, mathematical formulations, and technical claims were manually verified by the authors. The problem formulation, method design, implementation, and experimental evaluation are the authors' own work, and the authors take full responsibility for the content of this paper.

\par
{
    \small
    \bibliographystyle{ieeenat_fullname}
    \bibliography{refs}
}
\end{document}